\documentclass[letterpaper, 10 pt, conference]{ieeeconf}  % Comment this line out if you need a4paper

\IEEEoverridecommandlockouts                              % This command is only needed if 
\usepackage{graphics} % for pdf, bitmapped graphics files
\usepackage{epsfig} % for postscript graphics files
\usepackage{mathptmx} % assumes new font selection scheme installed
\usepackage{amsmath} % assumes amsmath package installed
\usepackage{amssymb}  % assumes amsmath package installed
\usepackage{cite}

\usepackage[normalem]{ulem}
\usepackage{picinpar}
\usepackage{url}
\usepackage{flushend}
\usepackage{colortbl}
\usepackage{soul}
\usepackage{multirow}
\usepackage{pifont}
\usepackage{color}
\usepackage{alltt}
\usepackage{hyperref}
\usepackage{siunitx}
\usepackage{breakurl}
\usepackage{epstopdf}
\usepackage{pbox}
\usepackage{subfigure}
\usepackage{threeparttable}
\usepackage{graphicx}
\usepackage{bm} 
\usepackage{adjustbox}
\usepackage{booktabs}
\usepackage[utf8]{inputenc}
\usepackage{booktabs}
\usepackage{threeparttable}
\usepackage{textcomp}
\usepackage{hyperref}
\usepackage{booktabs}
\usepackage{float}
\usepackage{indentfirst}
\usepackage{multirow}
\usepackage{multicol}
\usepackage[table,xcdraw]{xcolor}
\usepackage{colortbl}
\usepackage{makecell}
\let\labelindent\relax
\usepackage{enumitem}
\usepackage{xcolor} % 确保加载了颜色包
\DeclareMathAlphabet{\mathcal}{OMS}{cmsy}{m}{n}  % 花体单独设置

\title{\LARGE \bf HyViGS-SLAM: Hybrid Gaussian Splatting SLAM with Classical Visual-Inertial Estimation and Geometric Foundation Model}

\author{Junxiang Pang, Lipu Zhou$^{*}$%
\thanks{The authors are with the Key Laboratory of Precision Opto-Mechatronics Technology, Ministry of Education, Beijing 100191, China, and also with the School of Instrumentation and Optoelectronic Engineering, Beihang University, Beijing 100191, China (e-mail: pangjunxiang@buaa.edu.cn; zhoulipu@buaa.edu.cn). \textit{(Corresponding author: Lipu Zhou.)}}%
}

\begin{document}

\bstctlcite{IEEEexample:BSTcontrol}

\maketitle
\thispagestyle{empty}
\pagestyle{empty}

%%%%%%%%%%%%%%%%%%%%%%%%%%%%%%%%%%%%%%ABSTRACT%%%%%%%%%%%%%%%%%%%%%%%%%%%%%%%%%%
\begin{abstract}
Gaussian Splatting (GS) enables SLAM systems to construct dense maps with high-quality rendering, but balancing localization accuracy, rendering quality, and computational efficiency remains challenging. Classical sparse SLAM provides efficient localization but limited geometric priors for Gaussian mapping, while learning-based dense visual estimation introduces substantial computational costs. Geometric foundation models (GFMs) offer an alternative by providing dense geometric priors through feed-forward inference. Therefore, we propose HyViGS-SLAM, an efficient hybrid GS-SLAM system that combines classical visual-inertial estimation with GFM in an asynchronous architecture. A classical visual-inertial estimator provides real-time pose estimates, while a GFM predicts dense geometric priors. The Gaussian mapper incrementally constructs and optimizes the map using these geometric priors. To further improve mapping efficiency, we organize Gaussian map expansion and optimization at the batch level and decouple density control from the number of optimization iterations. Experiments on multiple real-world datasets demonstrate that HyViGS-SLAM achieves competitive localization accuracy and high-quality rendering while reducing computational and memory requirements. Across ORI sequences R03--R05, HyViGS-SLAM achieves $2.36$--$3.02\times$ the reported frame rates of VINGS-Mono and VIGS-SLAM, with $57.9\%$--$71.8\%$ lower reported peak GPU memory usage. We will release our source code at \url{https://geneta2580.github.io/HyViGS-SLAM.io/}.

\end{abstract}

%%%%%%%%%%%%%%%%%%%%%%%%%%%%%%%%%%%%%%INTRODUCTION%%%%%%%%%%%%%%%%%%%%%%%%%%%%%%%%%%
\section{Introduction}
% SLAM背景，同时说明传统视觉-惯性SLAM的不足（稀疏），引出3DGS，GS-SLAM的不足，然后说明GS-SLAM的挑战（实时性和一定精度下定位/建图共存）
Simultaneous localization and mapping (SLAM) is fundamental to autonomous robots for perceiving and understanding unknown environments. Classical visual-inertial SLAM enables accurate and efficient metric localization~\cite{vins-mono, orb-slam3}, but typically represents the environment using sparse landmarks, which provide limited support for tasks such as novel view synthesis, path planning, and obstacle avoidance. The emergence of 3D Gaussian Splatting (3DGS)~\cite{3dgs} has enabled SLAM systems to construct dense and photorealistic scene representations~\cite{monogs, photo-slam}. However, maintaining accurate localization and high-quality rendering while achieving efficient online operation remains challenging.

\begin{figure}[t]
    \centering
    \includegraphics[width=\linewidth]{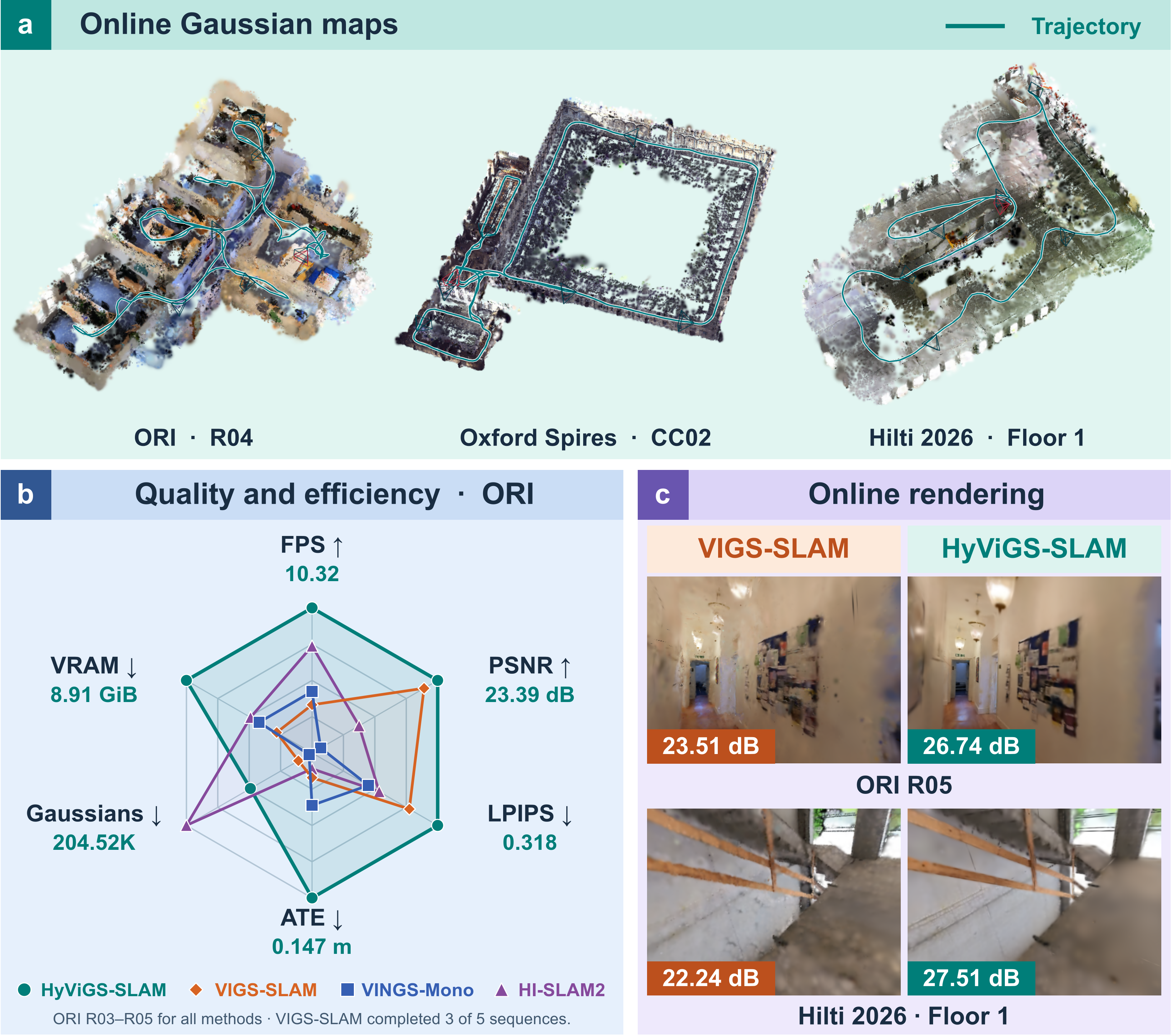}
    \vspace{-0.6cm}
    \caption{\textbf{Online mapping and rendering results.}
    (a) Gaussian maps and estimated trajectories (cyan) across three datasets.
    (b) Quality and efficiency comparison on the three ORI sequences (R03--R05) completed by all four methods. Larger radial values indicate better performance.
    (c) Online renderings of VIGS-SLAM~\cite{vigs-slam} and HyViGS-SLAM with per-view PSNR values.}
    \label{fig:motivation}
    \vspace{-0.8cm}
\end{figure}

% 对已有GS-SLAM进行分类，同时说明存在的问题，引出下文的GFM
Existing GS-based SLAM systems adopt different approaches to camera tracking and geometric estimation. Some methods directly use Gaussian maps for camera tracking and scene reconstruction~\cite{monogs,splatam}, while others build upon classical sparse visual SLAM~\cite{photo-slam}, achieving efficient localization but providing limited geometric priors for Gaussian map initialization. To obtain richer geometric information, recent methods use learning-based dense visual or visual-inertial estimation frameworks~\cite{splat-slam,hi-slam2,vings-mono,vigs-slam} to jointly optimize camera poses and dense depth estimates. However, dense optical flow estimation and iterative bundle adjustment require substantial computation and GPU memory~\cite{droid-slam,splat-slam}.

% 引入GFM，说明GFM在GS-SLAM中的应用，通常直接使用GFM的pose结果，但是传统方法实际上也能提供好的pose估计
% 因此将pose任务传统方法，稠密几何交给GFM，然后引出我们的解耦方法
Geometric foundation models (GFMs)~\cite{dust3r,mast3r,vggt,depth-anything3} predict dense scene geometry from multiple images through feed-forward inference, offering an alternative to iterative dense geometric estimation. Recent GFM-based GS-SLAM methods~\cite{opengs-slam,geogs-slam,vggt-gs-slam} use GFM predictions for both camera pose estimation and Gaussian map initialization, followed by further optimization of camera poses and scene representations. However, camera pose estimation and dense mapping have different real-time requirements. Specifically, while camera tracking requires high-frequency updates, dense geometric prediction and Gaussian map optimization can operate at lower frequencies. Classical visual-inertial estimation can provide accurate and efficient localization, while GFMs can provide dense geometric priors for Gaussian mapping. Camera tracking can thus run independently of GFM inference and Gaussian map optimization.

% 介绍我们的解耦方法，三方面出发，核心点在gaussian mapping
Motivated by these observations, we propose HyViGS-SLAM, an efficient hybrid monocular visual-inertial Gaussian SLAM system that decouples localization, dense geometric prediction, and Gaussian mapping into three asynchronous modules. A classical visual-inertial estimator provides high-frequency pose estimation, while a GFM performs batch-wise geometric prediction conditioned on the estimated camera poses. Based on the resulting dense geometric priors, we develop an efficient Gaussian mapping strategy that sparsely initializes Gaussian primitives and performs parameter optimization after incorporating an entire batch of keyframes. Furthermore, we decouple density control from the optimization budget and schedule it according to batch progress to reduce redundant Gaussian primitives and improve mapping efficiency. These designs enable HyViGS-SLAM to achieve competitive localization accuracy and high-quality rendering with reduced computational and memory costs. Fig.~\ref{fig:motivation} illustrates the resulting balance between online rendering quality, processing speed, and map compactness on the ORI dataset~\cite{scarf-slam}.

Our main contributions can be summarized as follows:
\begin{itemize}[leftmargin=*]
    \item \textbf{Hybrid GS-SLAM Architecture:}
    We propose HyViGS-SLAM, which combines classical visual-inertial estimation for efficient localization with a GFM that provides dense geometric priors for Gaussian mapping. The three modules run asynchronously to improve online efficiency.

    \item \textbf{Efficient Batch-wise Gaussian Mapping:}
    We develop an efficient mapping strategy based on batch-wise geometric predictions, incorporating sparse Gaussian initialization, batch-wise map expansion and optimization, and decoupled density control to reduce map redundancy and computational costs.

    \item \textbf{Extensive Real-world Dataset Evaluation:}
    Experiments on real-world indoor and outdoor datasets demonstrate competitive localization accuracy and a better balance between rendering quality and computational efficiency.
\end{itemize}

%%%%%%%%%%%%%%%%%%%%%%%%%%%%%%%%%%%%%%RELATED WORK%%%%%%%%%%%%%%%%%%%%%%%%%%%%%%
\section{Related Work}
\subsection{Visual-Inertial SLAM} 
% 传统VI-SLAM
Visual-inertial SLAM achieves metric motion estimation by fusing visual and inertial measurements. Classical methods include filter-based approaches, such as MSCKF~\cite{msckf} and OpenVINS~\cite{openvins}, and optimization-based approaches, such as OKVIS~\cite{okvis}, VINS-Mono~\cite{vins-mono}, and ORB-SLAM3~\cite{orb-slam3}.

% 学习式VI-SLAM，缺点在于稠密关系开销较大
Learning-based visual-inertial SLAM methods incorporate dense visual constraints into camera motion estimation. DVI-SLAM~\cite{dvi-slam} incorporates visual and inertial constraints into differentiable optimization, while DBA-Fusion~\cite{dba-fusion} combines the dense bundle adjustment (DBA) of DROID-SLAM~\cite{droid-slam} with classical factor graph optimization for multi-sensor fusion. Although these methods provide dense geometric estimates, iterative dense correspondence estimation and joint optimization of camera poses and dense depth incur substantial computational costs. In contrast, our system separates localization from dense geometric estimation, using classical visual-inertial estimation for efficient pose estimation and a feed-forward GFM to provide dense geometric priors for Gaussian mapping.

\subsection{Geometric Foundation Models for SLAM} 
% 先介绍GFM
Recent geometric foundation models (GFMs) have introduced feed-forward approaches to dense geometric estimation. DUSt3R~\cite{dust3r} directly predicts 3D point maps from image pairs without explicit feature matching or triangulation, while MASt3R~\cite{mast3r} introduces local descriptors for cross-view matching. VGGT~\cite{vggt} extends geometric prediction to multiple views, jointly estimating camera parameters, depth, and point maps. Depth Anything 3 (DA3)~\cite{depth-anything3} further supports flexible multi-view inputs and optional camera pose conditioning.

% GFM在SLAM中的应用
These models have been applied to SLAM for motion estimation and dense reconstruction. MASt3R-SLAM~\cite{mast3r-slam} uses learned point maps and correspondences for camera tracking and global optimization, while VGGT-SLAM~\cite{vggt-slam} and VGGT-SLAM 2.0~\cite{vggt-slam2.0} construct and align submaps for long-sequence reconstruction. MASt3R-Fusion~\cite{mast3r-fusion} and FoundationVIO~\cite{foundationvio} further integrate geometric predictions with inertial measurements for metric motion estimation.

% 混合式SLAM，我们与现有混合式SLAM的关系，扩展到GS-mapping
Hybrid approaches combine classical geometric estimation with GFMs. HyVGGT-VO~\cite{hyvggt-vo} combines classical visual odometry with feed-forward geometric prediction to improve tracking robustness. ScaRF-SLAM~\cite{scarf-slam} separates classical visual localization from dense reconstruction and performs frame-level and submap-level scale optimization. DAVIO~\cite{davio} uses a GFM for visual-inertial initialization and subsequently performs pose-conditioned geometric prediction using VIO estimates. Our work extends this hybrid architecture to Gaussian SLAM, combining classical visual-inertial localization with GFM-based dense geometric priors for efficient Gaussian mapping.

%%%%%%%%%%%%%%%%%%% Fig.2 System Overview图片可以出现在第三页页首 %%%%%%%%%%%%%%%%%%%
\begin{figure*}[t]
  \centering
  \includegraphics[width=0.95\linewidth]{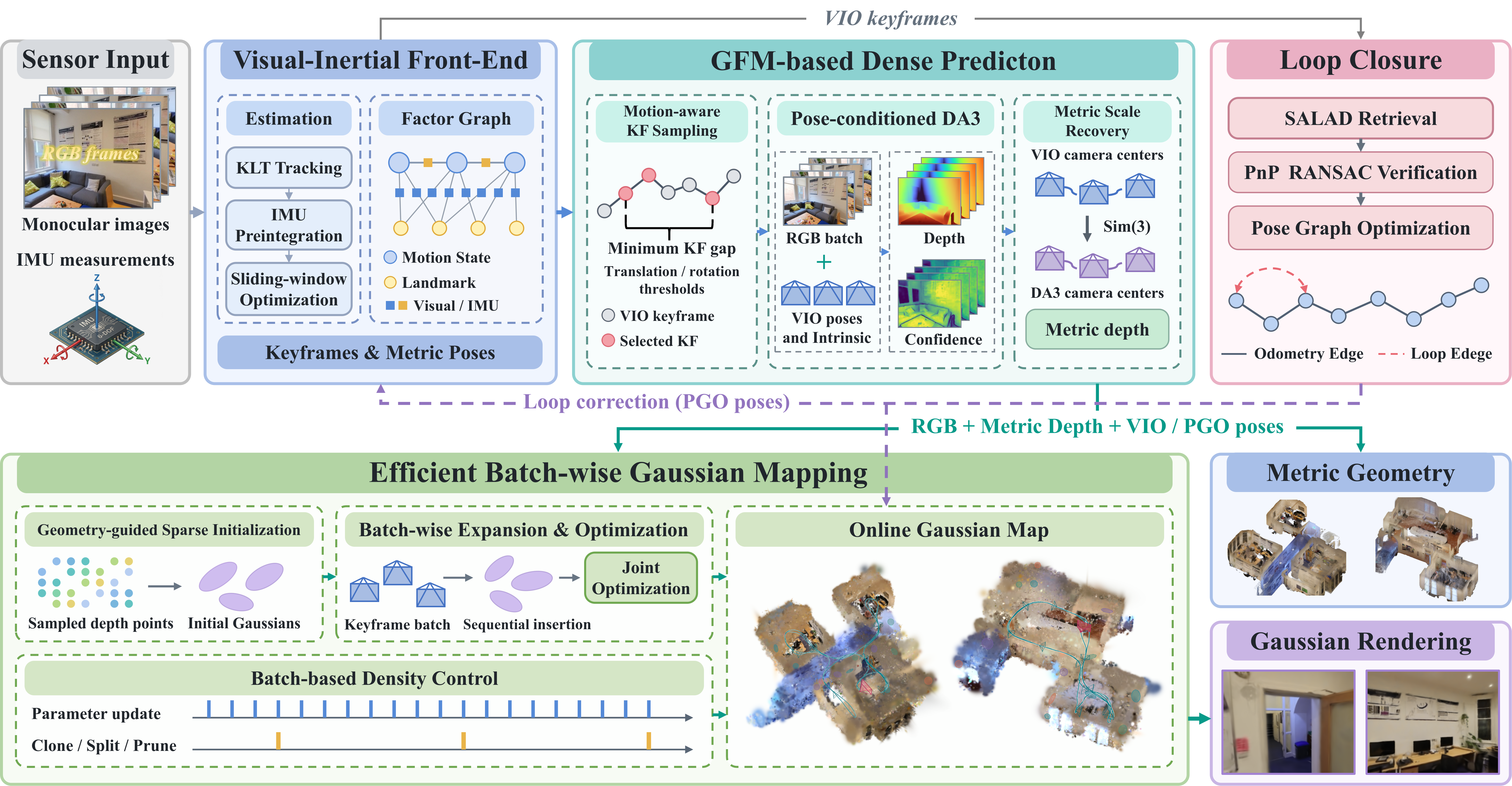}
  \vspace{-0.1cm}
  \caption{System overview of HyViGS-SLAM, which integrates classical visual-inertial estimation, GFM-based dense geometric prediction, and efficient batch-wise Gaussian mapping within a decoupled architecture.}
  \label{fig:system}
  \vspace{-0.5cm}
\end{figure*}
%%%%%%%%%%%%%%%%%%% Fig.2 System Overview图片可以出现在第三页页首 %%%%%%%%%%%%%%%%%%%

\subsection{Gaussian Splatting SLAM}
% 普通GS-SLAM
3D Gaussian Splatting (3DGS)~\cite{3dgs} represents scene geometry and appearance using explicit Gaussian primitives and supports efficient photorealistic rendering through differentiable rasterization. MonoGS~\cite{monogs} and SplaTAM~\cite{splatam} optimize camera poses and Gaussian maps through rendering losses, while Photo-SLAM~\cite{photo-slam} combines classical feature-based SLAM with Gaussian mapping. Splat-SLAM~\cite{splat-slam} and HI-SLAM2~\cite{hi-slam2} adopt learning-based dense visual estimation and monocular depth priors to improve reconstruction quality.

% VI-GS-SLAM
Recent GS-SLAM systems further integrate inertial measurements to improve localization robustness. MM3DGS-SLAM~\cite{mm3dgs-slam} combines visual, depth, and inertial measurements for motion estimation and Gaussian mapping. VINGS-Mono~\cite{vings-mono} uses dense visual-inertial estimation to construct metric 2D Gaussian maps, while VIGS-SLAM~\cite{vigs-slam} jointly optimizes camera poses, dense depth, and inertial states through tightly coupled visual-inertial bundle adjustment.

% GFM-based-SLAM
Recent GS-SLAM systems integrate GFMs for camera pose estimation and Gaussian mapping. OpenGS-SLAM~\cite{opengs-slam} uses learned point maps for camera pose estimation and jointly optimizes camera poses and Gaussian maps through differentiable rendering. GeoGS-SLAM~\cite{geogs-slam} combines feed-forward geometric priors with photometric and geometric optimization. VGGT-GS SLAM~\cite{vggt-gs-slam} uses predicted camera poses and depth estimates for submap-level Gaussian bundle adjustment. Our system uses classical visual-inertial estimation to maintain the metric camera trajectory and a GFM to predict dense geometric priors. This allows camera tracking to run independently of GFM inference and Gaussian map optimization.

%%%%%%%%%%%%%%%%%%%%%%%%%%%%%%%%%%%%%%METHODOLOGY%%%%%%%%%%%%%%%%%%%%%%%%%%%%%%
\section{Methodology}
%%%%%%%%%%%%%%%%%%%%%%%%%%%%%% 系统框架 %%%%%%%%%%%%%%%%%%%%%%%%%%%%%%
\subsection{System Overview} 

Fig.~\ref{fig:system} shows the three asynchronous modules of HyViGS-SLAM: visual-inertial state estimation, GFM-based dense geometric prediction, and Gaussian mapping. Given monocular images and inertial measurements, the visual-inertial estimator provides high-frequency metric poses and selects keyframes. A subset of these keyframes is organized into non-overlapping batches for pose-conditioned geometric prediction. The predicted depth estimates are scaled to metric units using VIO poses and then used for Gaussian initialization, map expansion, and optimization. This architecture allows pose estimation to proceed independently of dense geometric prediction and Gaussian map optimization. Upon loop closure, global pose graph optimization updates the camera poses, and the corresponding corrections are applied to the Gaussian map.

%%%%%%%%%%%%%%%%%%%%%%%%%%%%%% VIO（PyVINS） %%%%%%%%%%%%%%%%%%%%%%%%%%%%%%
\subsection{Visual-Inertial State Estimation}

We develop PyVINS, a visual-inertial estimator implemented in pure Python using GTSAM~\cite{gtsam} for factor graph optimization. PyVINS tightly couples sparse visual observations with IMU preintegration in a sliding-window optimization framework. The state at frame $i$ is defined as $\mathbf{x}_i=(\mathbf{R}_{wb_i},\mathbf{p}_{wb_i},\mathbf{v}_{w_i},\mathbf{b}_{a_i},\mathbf{b}_{g_i})$, consisting of the IMU orientation, position, velocity, and accelerometer and gyroscope biases. Each landmark $l$ is parameterized by its inverse distance $\rho_l$ along the bearing vector in its host frame.

We jointly optimize the states and landmark parameters within the sliding window by minimizing
\begin{equation}
    \mathcal{L}_{\mathrm{VIO}} = \mathcal{L}_{\mathrm{prior}} + \sum_{(i,j)\in\mathcal{I}} \|\mathbf{r}_{ij}^{\mathrm{IMU}}\|_{\Sigma_{ij}}^2 + \sum_{(i,l)\in\mathcal{O}} \psi(\|\mathbf{r}_{il}^{\mathrm{vis}}\|_{\Sigma_{il}}^2),
\end{equation}
where $\mathcal{L}_{\mathrm{prior}}$ is the marginalization prior, and $\mathbf{r}_{ij}^{\mathrm{IMU}}$ and $\mathbf{r}_{il}^{\mathrm{vis}}$ denote the IMU preintegration and visual bearing residuals, respectively. $\mathcal{I}$ and $\mathcal{O}$ denote the sets of inertial constraints and visual observations, $\Sigma$ denotes the corresponding covariance matrix, and $\psi(\cdot)$ is the Huber loss function.

PyVINS provides high-frequency metric camera poses and keyframes for subsequent geometric prediction.

%%%%%%%%%%%%%%%%%%%%%%%%%%%%%% GFM尺度恢复推理 %%%%%%%%%%%%%%%%%%%%%%%%%%%%%%
\subsection{GFM-based Dense Geometric Prediction}

VIO selects keyframes based on feature tracking and image parallax. To reduce redundant GFM inference, we further select keyframes based on camera motion. A candidate keyframe $i$ is selected if
\begin{equation}
    i-j\geq N_{\min}\ \land\ (d_{ij}>\tau_t\ \lor\ \theta_{ij}>\tau_r),
\end{equation}
where $j$ denotes the last selected GFM keyframe, $d_{ij}$ and $\theta_{ij}$ are the relative translation distance and rotation angle, respectively, and $N_{\min}$ is the minimum keyframe interval.

We group the selected keyframes into batches $\mathcal{K}_b$ and use DA3~\cite{depth-anything3} to predict depth maps $\hat{D}_i$, confidence maps $\hat{C}_i$, and camera poses conditioned on the VIO estimates. To recover metric scale, we align the predicted camera centers $\hat{\mathbf{c}}_i$ with the VIO camera centers $\mathbf{c}_i$ using the Umeyama method~\cite{umeyama}:

\begin{equation}
    (s_b^*,\mathbf{R}_b^*,\mathbf{t}_b^*) = \underset{s_b>0,\mathbf{R}_b\in SO(3),\mathbf{t}_b}{\arg\min}\sum_{i\in\mathcal{K}_b}\|\mathbf{c}_i-(s_b\mathbf{R}_b\hat{\mathbf{c}}_i+\mathbf{t}_b)\|_2^2.
\end{equation}

Only the scale component $s_b^*$ is used to recover metric depth as $D_i^m=s_b^*\hat{D}_i$. The resulting depth maps are back-projected into the world frame using the VIO camera poses and corresponding preprocessed camera intrinsics, providing dense metric geometric priors for subsequent Gaussian mapping.

%%%%%%%%%%%%%%%%%%%%%%%%%%%%%% 高斯建图机制 %%%%%%%%%%%%%%%%%%%%%%%%%%%%%%
\subsection{Efficient Batch-wise Gaussian Mapping}

\begin{figure}[t]
  \centering
  \includegraphics[width=\columnwidth]{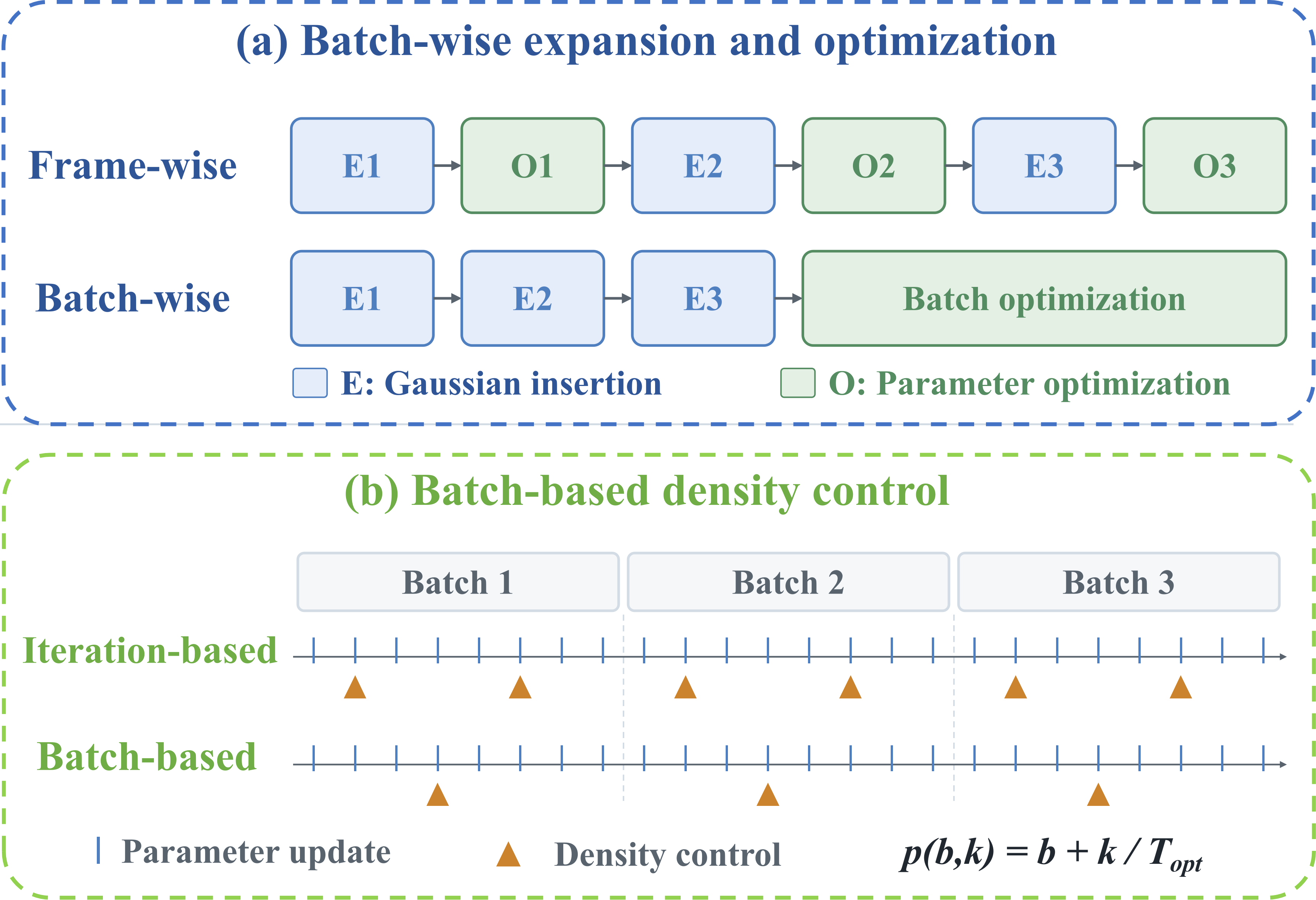}
  \vspace{-0.6cm}
  \caption{Batch-wise Gaussian mapping. (a) Gaussians from all keyframes in a batch are inserted before joint optimization. (b) Batch-based density control schedules structural updates according to batch progress, independently of the number of optimization iterations per batch.}
  \label{fig:batch-gaussian}
  \vspace{-0.5cm}
\end{figure}

%%% 高斯基本背景和初始化方式 %%%
\noindent\textbf{Gaussian Representation and Initialization.}
We represent the scene as a set of 3D Gaussians $\mathcal{G}=\{g_j\}_{j=1}^{N}$, where $g_j=(\bm{\mu}_j,\mathbf{q}_j,\mathbf{s}_j,\alpha_j,\mathbf{c}_j)$ denotes the center, rotation quaternion, scale, opacity, and spherical harmonics (SH) coefficients, respectively.

To reduce map redundancy, we randomly sample a predefined fraction of valid pixels within a specified depth range and above a confidence threshold determined from the current frame's confidence distribution. We initialize Gaussian centers and zero-order SH coefficients from the sampled 3D points and RGB colors. Initial isotropic scales are determined by local nearest-neighbor distances, with identity rotations and an opacity of 0.5.

%%% 按照batch组织的map扩展和优化方式 %%%
\noindent\textbf{Batch-wise Map Expansion and Optimization.} 
Conventional online Gaussian mapping alternates between map expansion and parameter optimization as new keyframes arrive. In our system, the GFM provides dense metric geometry for multiple keyframes in each batch. As shown in Fig.~\ref{fig:batch-gaussian}(a), we sequentially initialize new Gaussians from all keyframes within the batch and update the local keyframe window accordingly. After the entire batch has been incorporated, we perform $T_{\mathrm{opt}}$ optimization iterations, allowing newly added Gaussians to be jointly optimized under multi-view observations. An initial optimization stage is performed on the first valid keyframe before applying batch-wise mapping.

We maintain a sliding window of the latest $N_w$ keyframes for local map optimization. At each iteration, all keyframes within the window and up to $N_h$ randomly sampled historical keyframes outside the window are used for training. Historical keyframes are sampled without replacement and resampled at each iteration to reduce forgetting during online mapping.

With camera poses and intrinsics fixed, we render color images $\widetilde{I}_i$ and depth maps $\widetilde{D}_i$ through differentiable Gaussian rasterization. Following HI-SLAM2~\cite{hi-slam2}, we use photometric and inverse-depth losses for Gaussian optimization:

\begin{equation}
\begin{aligned}
    \mathcal{L}_{\mathrm{rgb}}^i &= (1-\lambda_s)\|\widetilde{I}_i-I_i\|_1+\lambda_s\mathcal{L}_{\mathrm{DSSIM}}^i, \\
    \mathcal{L}_d^i &= \|\widetilde{D}_i^{-1}-(D_i^m)^{-1}\|_1,
\end{aligned}
\end{equation}
where $\lambda_s$ controls the contribution of the structural similarity loss, and the inverse-depth loss is computed only over valid depth pixels. Together with normal supervision, isotropic regularization, and multi-view geometric consistency, the overall optimization objective is defined as

\begin{equation}
\begin{aligned}
    \mathcal{L} ={}& \sum_{i\in\mathcal{V}}(\lambda_{\mathrm{rgb}}\mathcal{L}_{\mathrm{rgb}}^i+\lambda_d\mathcal{L}_d^i+\lambda_n\mathcal{L}_n^i) \\
    &+\lambda_{\mathrm{iso}}\mathcal{L}_{\mathrm{iso}}+\lambda_{\mathrm{mv}}\mathcal{L}_{\mathrm{mv}},
\end{aligned}
\end{equation}
where $\mathcal{V}$ is the selected set of training views, and $\mathcal{L}_n$, $\mathcal{L}_{\mathrm{iso}}$, and $\mathcal{L}_{\mathrm{mv}}$ denote the normal, isotropic regularization, and multi-view consistency losses, respectively. All Gaussian parameters are updated using Adam with the gradients accumulated from the selected training views.

%%% k基于batch的高斯密度结构调整 %%%
% Queue both two-column comparison tables for the top of page 5.
%%%%%%%%%%%%%%%%%%%%%%%%%%%%%% TABLE I %%%%%%%%%%%%%%%%%%%%%%%%%%%%%%
\begin{table*}[t]
    \centering
    \caption{Tracking accuracy (ATE RMSE in m) on ORI, Oxford Spires, and Hilti 2026.}
    \label{tab:tracking}
    \setlength{\tabcolsep}{2.5pt}
    \renewcommand{\arraystretch}{1.15}
    \resizebox{\textwidth}{!}{
    \begin{tabular}{llcccccccccccccccccc}
        \toprule
        \multirow{2}{*}{Group} & \multirow{2}{*}{Method}
        & \multicolumn{6}{c}{ORI}
        & \multicolumn{6}{c}{Oxford Spires}
        & \multicolumn{6}{c}{Hilti 2026} \\
        \cmidrule(lr){3-8}
        \cmidrule(lr){9-14}
        \cmidrule(lr){15-20}
        & & R01 & R02 & R03 & R04 & R05 & Mean
        & BP05 & CC02 & CC03 & CC05 & BL02 & Mean
        & F1 & F3 & F5 & EG & UG1 & Mean \\
        \midrule
        \multirow{3}{*}{\shortstack[l]{Visual-Inertial\\SLAM}} & ORB-SLAM3
        & \underline{0.179} & 0.133 & 0.198 & 0.318 & 0.340 & 0.234
        & \underline{1.782} & 1.754 & 0.412 & \textbf{0.845} & 13.166 & 3.592
        & $\times$ & $\times$ & $\times$ & $\times$ & $\times$ & -- \\

        & VINS-Mono
        & 0.277 & 0.857 & 0.166 & 0.187 & 1.822 & 0.662
        & 4.141 & 1.417 & 0.425 & 1.278 & 9.315 & \underline{3.315}
        & 14.381 & $\times$ & 12.531 & 30.051 & 14.608 & -- \\

        & MASt3R-Fusion
        & \textbf{0.068} & \textbf{0.036} & \textbf{0.036} & \textbf{0.061} & 0.077 & \textbf{0.056}
        & 11.099 & 2.446 & \underline{0.252} & 1.664 & 5.295 & 4.151
        & 0.435 & \textbf{0.383} & \textbf{0.395} & \textbf{0.382} & 0.722 & \textbf{0.463} \\

        \midrule
        \multirow{4}{*}{Visual GS-SLAM} & MonoGS
        & 4.455 & 3.722 & 3.488 & 3.558 & 3.438 & 3.732
        & 43.120 & 38.480 & 11.860 & 4.017 & 52.200 & 29.935
        & 6.769 & 7.211 & 11.753 & 9.619 & 12.789 & 9.628 \\

        & Photo-SLAM
        & 5.151 & 0.169 & 1.864 & 0.201 & 0.059 & 1.489
        & 17.430 & \underline{0.694} & 3.076 & 34.170 & 76.760 & 26.426
        & 8.831 & 11.924 & 10.388 & 8.801 & 5.174 & 9.024 \\

        & Splat-SLAM
        & 5.061 & 0.674 & 0.133 & 0.962 & \textbf{0.040} & 1.374
        & 7.868 & 8.737 & 1.915 & 11.510 & 5.524 & 7.111
        & 3.105 & 7.895 & $\times$ & 7.058 & 2.024 & -- \\

        & HI-SLAM2
        & 1.485 & \underline{0.037} & 3.788 & \underline{0.096} & \underline{0.056} & 1.092
        & 34.289 & 38.502 & 0.415 & 16.145 & 25.706 & 23.011
        & \underline{0.394} & 8.656 & 5.954 & 5.635 & 7.716 & 5.671 \\

        \midrule
        \multirow{3}{*}{\shortstack[l]{Visual-Inertial\\GS-SLAM}} & VINGS-Mono
        & 0.239 & 0.310 & 0.371 & 0.271 & 0.553 & 0.349
        & $\times$ & 1.555 & $\times$ & 1.923 & \underline{2.116} & --
        & 1.361 & $\times$ & $\times$ & $\times$ & \underline{0.563} & -- \\

        & VIGS-SLAM
        & $\times$ & $\times$ & 0.236 & 0.665 & 1.599 & --
        & $\times$ & 7.004 & 0.573 & 6.299 & 33.313 & --
        & 1.012 & 2.279 & $\times$ & 2.006 & 0.981 & -- \\

        \cmidrule(l){2-20}
        & \textbf{Ours}
        & 0.222 & 0.154 & \underline{0.088} & 0.153 & 0.200 & \underline{0.163}
        & \textbf{0.397} & \textbf{0.571} & \textbf{0.124} & \underline{1.067} & \textbf{0.897} & \textbf{0.611}
        & \textbf{0.303} & \underline{0.841} & \underline{0.822} & \underline{0.565} & \textbf{0.251} & \underline{0.556} \\
        \bottomrule
    \end{tabular}
    }
    \par\smallskip
    \begin{minipage}{\textwidth}
        \footnotesize\raggedright
        \textit{Note.} In all tables, the best and second-best results are shown in bold and underlined, respectively.\\
        $\times$ indicates tracking failure or an ATE above 100~m. Mean values are reported only for methods completing all sequences on the corresponding dataset.
        \par
        Hilti sequences follow the naming convention \texttt{floor\_<ID>\_<date>\_run\_1}: F1 (2025-05-05), F3/F5/EG (2025-12-02), and UG1 (2025-12-03).
    \end{minipage}
\end{table*}

%%%%%%%%%%%%%%%%%%%%%%%%%%%%%% TABLE I %%%%%%%%%%%%%%%%%%%%%%%%%%%%%%

%%%%%%%%%%%%%%%%%%%%%%%%%%%%%% TABLE II %%%%%%%%%%%%%%%%%%%%%%%%%%%%%%
\begin{table*}[t]
    \centering
    \caption{Quantitative comparison of online rendering quality on ORI, Oxford Spires, and Hilti 2026.}
    \label{tab:rendering}
    \setlength{\tabcolsep}{4pt}
    \renewcommand{\arraystretch}{1.15}
    \resizebox{\textwidth}{!}{
    \begin{tabular}{llcccccccccccccccccc}
        \toprule
        \multirow{2}{*}{Metric} & \multirow{2}{*}{Method}
        & \multicolumn{6}{c}{ORI}
        & \multicolumn{6}{c}{Oxford Spires}
        & \multicolumn{6}{c}{Hilti 2026} \\
        \cmidrule(lr){3-8}
        \cmidrule(lr){9-14}
        \cmidrule(lr){15-20}
        & & R01 & R02 & R03 & R04 & R05 & Mean
        & BP05 & CC02 & CC03 & CC05 & BL02 & Mean
        & F1 & F3 & F5 & EG & UG1 & Mean \\
        \midrule

        \multirow{7}{*}{\textbf{PSNR (dB) $\uparrow$}} & MonoGS
        & 19.16 & 15.65 & 14.39 & 15.14 & 21.81 & 17.23
        & 18.11 & 14.01 & 16.64 & 18.81 & 13.47 & 16.21
        & 11.43 & 14.68 & 14.60 & 16.06 & 16.85 & 14.72 \\

        & Photo-SLAM
        & 15.42 & 15.94 & 12.67 & 14.42 & 17.06 & 15.10
        & \underline{18.14} & 16.46 & 15.44 & 12.91 & 13.71 & 15.33
        & 13.67 & 13.54 & \underline{16.47} & 17.81 & \underline{20.24} & 16.35 \\

        & Splat-SLAM
        & 11.96 & 13.70 & 12.42 & 13.66 & 15.16 & 13.38
        & 14.01 & 12.76 & 15.31 & 13.01 & 14.79 & 13.98
        & 12.20 & 14.36 & $\times$ & 9.61 & 15.93 & -- \\

        & HI-SLAM2
        & \underline{21.33} & \textbf{21.95} & 18.54 & 17.57 & 19.70 & \underline{19.82}
        & 16.48 & 13.86 & 21.12 & 12.82 & 18.37 & 16.53
        & 15.32 & 20.98 & 15.51 & 20.64 & 19.66 & \underline{18.42} \\

        & VINGS-Mono
        & 13.30 & 11.63 & 11.29 & 11.53 & 12.76 & 12.10
        & 5.97 & 11.06 & $\times$ & 13.49 & 9.62 & --
        & 12.53 & 10.22 & 9.98 & 9.68 & 14.21 & 11.32 \\

        & VIGS-SLAM
        & $\times$ & $\times$ & \underline{22.47} & \textbf{23.94} & \underline{22.60} & --
        & 10.44 & \underline{17.55} & \underline{23.06} & \textbf{23.44} & \textbf{21.38} & \underline{19.17}
        & \textbf{22.33} & \textbf{22.33} & $\times$ & \underline{21.96} & \textbf{23.99} & -- \\

        \cmidrule(l){2-20}
        & \textbf{Ours}
        & \textbf{22.12} & \underline{20.74} & \textbf{23.28} & \underline{21.94} & \textbf{24.96} & \textbf{22.61}
        & \textbf{24.91} & \textbf{20.60} & \textbf{23.11} & \underline{22.74} & \underline{20.93} & \textbf{22.46}
        & \underline{22.06} & \underline{21.89} & \textbf{22.27} & \textbf{22.98} & 20.03 & \textbf{21.84} \\

        \midrule
        \multirow{7}{*}{\textbf{SSIM $\uparrow$}} & MonoGS
        & 0.760 & 0.727 & 0.687 & 0.696 & 0.806 & \underline{0.735}
        & 0.569 & 0.511 & 0.604 & 0.621 & 0.435 & 0.548
        & 0.517 & 0.518 & 0.680 & 0.656 & 0.776 & 0.629 \\

        & Photo-SLAM
        & 0.730 & \underline{0.745} & 0.679 & 0.700 & 0.758 & 0.722
        & \underline{0.578} & \underline{0.580} & 0.656 & 0.519 & 0.474 & 0.561
        & 0.567 & 0.648 & \underline{0.772} & \underline{0.769} & \underline{0.815} & \underline{0.714} \\

        & Splat-SLAM
        & 0.631 & 0.664 & 0.604 & 0.651 & 0.690 & 0.648
        & 0.479 & 0.427 & 0.505 & 0.352 & 0.493 & 0.451
        & 0.656 & 0.640 & $\times$ & 0.491 & 0.730 & -- \\

        & HI-SLAM2
        & \underline{0.763} & \textbf{0.778} & 0.702 & 0.687 & 0.714 & 0.729
        & 0.515 & 0.517 & 0.762 & 0.331 & 0.577 & 0.540
        & 0.617 & 0.760 & 0.670 & 0.760 & 0.753 & 0.712 \\

        & VINGS-Mono
        & 0.501 & 0.446 & 0.409 & 0.432 & 0.489 & 0.455
        & 0.032 & 0.367 & $\times$ & 0.485 & 0.411 & --
        & 0.591 & 0.071 & 0.444 & 0.349 & 0.645 & 0.420 \\

        & VIGS-SLAM
        & $\times$ & $\times$ & \underline{0.796} & \textbf{0.825} & \underline{0.812} & --
        & 0.383 & 0.569 & \underline{0.790} & \underline{0.768} & \underline{0.626} & \underline{0.627}
        & \underline{0.807} & \underline{0.769} & $\times$ & 0.763 & \textbf{0.819} & -- \\

        \cmidrule(l){2-20}
        & \textbf{Ours}
        & \textbf{0.780} & 0.737 & \textbf{0.798} & \underline{0.765} & \textbf{0.843} & \textbf{0.785}
        & \textbf{0.729} & \textbf{0.738} & \textbf{0.818} & \textbf{0.794} & \textbf{0.721} & \textbf{0.760}
        & \textbf{0.821} & \textbf{0.792} & \textbf{0.811} & \textbf{0.807} & 0.754 & \textbf{0.797} \\

        \midrule
        \multirow{7}{*}{\textbf{LPIPS $\downarrow$}} & MonoGS
        & \underline{0.476} & 0.623 & 0.603 & 0.637 & \underline{0.419} & \underline{0.552}
        & 0.693 & 0.755 & 0.627 & 0.480 & 0.677 & 0.646
        & 0.753 & 0.634 & 0.623 & 0.590 & 0.505 & 0.621 \\

        & Photo-SLAM
        & 0.654 & 0.633 & 0.727 & 0.696 & 0.623 & 0.667
        & \underline{0.568} & 0.659 & 0.682 & 0.697 & 0.583 & 0.638
        & 0.719 & 0.677 & \underline{0.611} & 0.599 & 0.503 & 0.622 \\

        & Splat-SLAM
        & 0.733 & 0.632 & 0.679 & 0.662 & 0.605 & 0.662
        & 0.712 & 0.756 & 0.605 & 0.742 & 0.723 & 0.708
        & 0.708 & 0.654 & $\times$ & 0.801 & 0.564 & -- \\

        & HI-SLAM2
        & 0.524 & \underline{0.454} & 0.578 & 0.650 & 0.583 & 0.558
        & 0.741 & 0.750 & 0.515 & 0.733 & 0.693 & 0.686
        & 0.704 & 0.583 & 0.692 & 0.560 & 0.523 & \underline{0.612} \\

        & VINGS-Mono
        & 0.660 & 0.733 & 0.717 & 0.708 & 0.697 & 0.703
        & 0.929 & 0.609 & $\times$ & 0.584 & 0.558 & --
        & 0.626 & 0.757 & 0.773 & 0.756 & 0.583 & 0.699 \\

        & VIGS-SLAM
        & $\times$ & $\times$ & \underline{0.416} & \textbf{0.378} & 0.433 & --
        & 0.781 & \underline{0.593} & \underline{0.371} & \underline{0.401} & \underline{0.531} & \underline{0.535}
        & \underline{0.485} & \underline{0.475} & $\times$ & \underline{0.465} & \underline{0.397} & -- \\

        \cmidrule(l){2-20}
        & \textbf{Ours}
        & \textbf{0.352} & \textbf{0.383} & \textbf{0.299} & \underline{0.383} & \textbf{0.272} & \textbf{0.338}
        & \textbf{0.323} & \textbf{0.355} & \textbf{0.297} & \textbf{0.370} & \textbf{0.391} & \textbf{0.347}
        & \textbf{0.388} & \textbf{0.412} & \textbf{0.403} & \textbf{0.348} & \textbf{0.371} & \textbf{0.384} \\

        \bottomrule
    \end{tabular}
    }
    \vspace{2pt}

    \begin{minipage}{\textwidth}
        \footnotesize\raggedright
        \textit{Note.} $\times$ denotes failure; -- indicates an incomplete dataset.
    \end{minipage}
    \vspace{-0.8cm}
\end{table*}

%%%%%%%%%%%%%%%%%%%%%%%%%%%%%% TABLE II %%%%%%%%%%%%%%%%%%%%%%%%%%%%%%

\noindent\textbf{Batch-based Density Control.} Gaussian mapping involves continuous parameter optimization and discrete density control through cloning, splitting, and pruning. Conventional methods perform density control at fixed iteration intervals, coupling the frequency of structural updates with the optimization budget. In batch-wise mapping, increasing the number of optimization iterations does not introduce additional geometric observations, but may trigger unnecessary structural updates.

As shown in Fig.~\ref{fig:batch-gaussian}(b), we schedule structural updates according to the batch progress rather than the actual iteration count. For the $k$-th optimization iteration of batch $b$, we define the continuous batch progress as
\begin{equation}
    p(b,k)=b+\frac{k}{T_{\mathrm{opt}}},
\end{equation}
where $b$ starts from zero and $k=1,\ldots,T_{\mathrm{opt}}$. Density control is triggered whenever the batch progress reaches or crosses a threshold
\begin{equation}
    p_m=p_0+m\Delta p,\quad m=0,1,\ldots,
\end{equation}
where $p_0$ is the initial trigger position and $\Delta p$ is the density control interval in batch units. For $B$ mapping batches, the number of density control operations is approximately $B/\Delta p$, independent of the per-batch optimization budget $T_{\mathrm{opt}}$.

During optimization, we accumulate screen-space gradients and maximum projected radii of visible Gaussians and apply standard cloning, splitting, and pruning criteria~\cite{3dgs,hi-slam2} when density control is triggered. The initial map optimization follows a separate density control schedule.

%%% 全局回环地图校正 %%%
\subsection{Global Map Correction}

We use SALAD~\cite{salad} to retrieve loop closure candidates and PnP for geometric verification. Once a loop is confirmed, pose graph optimization (PGO) is performed asynchronously.

Following HI-SLAM2~\cite{hi-slam2}, each Gaussian remains associated with its initialization keyframe during map optimization and densification. Given the pose correction $\Delta\mathbf{T}_i=\mathbf{T}_{wc_i}^{\mathrm{new}}(\mathbf{T}_{wc_i}^{\mathrm{old}})^{-1}$, the associated Gaussian centers and rotations are updated as
\[
    \boldsymbol{\mu}_j'=\Delta\mathbf{R}_i\boldsymbol{\mu}_j+\Delta\mathbf{t}_i,\qquad \mathbf{R}_j'=\Delta\mathbf{R}_i\mathbf{R}_j.
\]
Since VIO provides metric scale, only rigid transformations are required. Both the Gaussian map and keyframe poses are corrected before each batch-wise map update.

%%%%%%%%%%%%%%%%%%%%%%%%%%%%%%%%%%%%%%EXPERIMENTS%%%%%%%%%%%%%%%%%%%%%%%%%%%%%%
\section{Experiments}
%%%%%%%%%%%%%%%%%%%%%%%%%%%%%% FIGURE %%%%%%%%%%%%%%%%%%%%%%%%%%%%%%
\begin{figure*}[t]
    \centering
    \includegraphics[width=\textwidth]{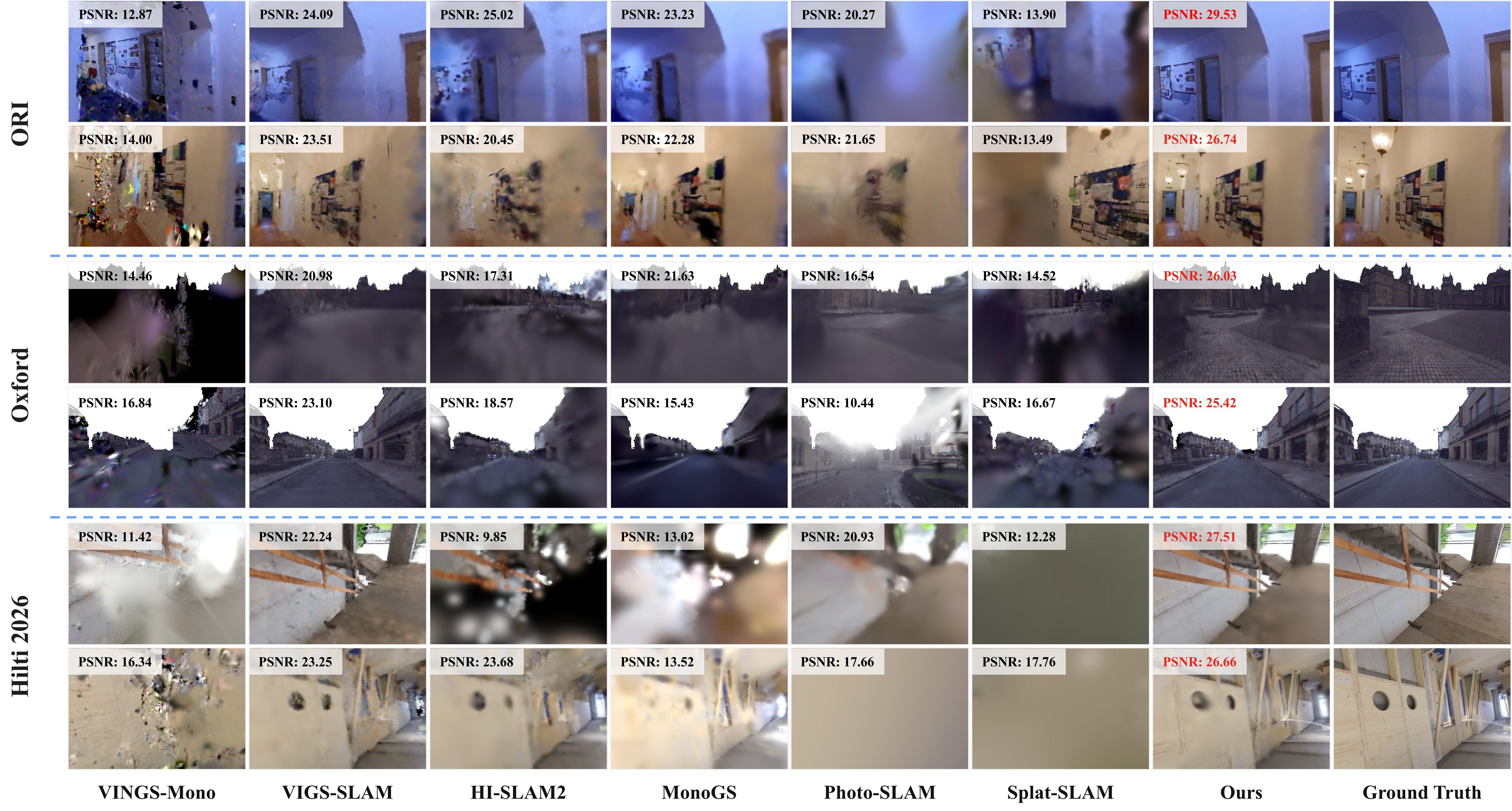}
    \vspace{-0.8cm}
    \caption{Qualitative comparison of \textbf{online rendering results} on the ORI, Oxford Spires, and Hilti 2026 datasets, with the highest PSNR values highlighted in red.}
    \label{fig:rendering_comparison}
    \vspace{-0.6cm}
\end{figure*}
%%%%%%%%%%%%%%%%%%%%%%%%%%%%%% FIGURE %%%%%%%%%%%%%%%%%%%%%%%%%%%%%%

\subsection{Experimental Setup}

\noindent\textbf{Datasets.} We evaluate HyViGS-SLAM on three real-world datasets: ORI~\cite{scarf-slam}, Hilti 2026~\cite{hilti2026}, and Oxford Spires~\cite{oxford-spires}. ORI contains complex multi-room and multi-floor indoor environments. Hilti 2026 is collected at construction sites with repetitive structures, weak textures, and varying illumination. Oxford Spires covers large-scale indoor and outdoor environments.

\noindent\textbf{Baselines.} We compare HyViGS-SLAM with two classical visual-inertial SLAM systems, ORB-SLAM3~\cite{orb-slam3} and VINS-Mono~\cite{vins-mono}, and the learning-based dense SLAM system MASt3R-Fusion~\cite{mast3r-fusion}. Our GS-SLAM baselines include MonoGS~\cite{monogs}, Photo-SLAM~\cite{photo-slam}, Splat-SLAM~\cite{splat-slam}, HI-SLAM2~\cite{hi-slam2}, VINGS-Mono~\cite{vings-mono}, and VIGS-SLAM~\cite{vigs-slam}.

\noindent\textbf{Evaluation Protocol.} All reported results are averaged over multiple independent runs. Localization accuracy is evaluated using absolute trajectory error (ATE), with loop closure enabled for all methods supporting it. We use Sim(3) alignment for monocular visual methods and SE(3) alignment for monocular visual-inertial methods. Rendering quality is evaluated using PSNR, SSIM, and LPIPS. Rendering metrics can still be reported when ATE exceeds 100~m. We render the Gaussian maps obtained from online mapping at all image timestamps within the estimated trajectory range. For Oxford Spires, identical sky masks are applied across all methods to exclude sky regions from rendering evaluation.

\noindent\textbf{Hardware.} All experiments are conducted on a workstation equipped with an Intel Xeon Platinum 8580 CPU and an NVIDIA RTX PRO 5000 GPU with 48 GB of memory.

\subsection{Tracking Accuracy}
Table~\ref{tab:tracking} presents the tracking accuracy on the three datasets. HyViGS-SLAM achieves the lowest mean ATE on Oxford Spires and the second-lowest on ORI and Hilti 2026, ranking first or second on 11 out of 15 sequences. On Oxford Spires, our method reduces the mean ATE by 81.6\% compared with the second-best method, VINS-Mono.

Several baselines exhibit tracking failures or large trajectory errors in challenging environments. ORB-SLAM3 loses tracking on all Hilti 2026 sequences. VIGS-SLAM fails to complete R02 and F5, while its ATE exceeds 100~m on R01 and BP05. VINGS-Mono fails on one sequence and produces trajectory errors exceeding 100~m on four others. In comparison, HyViGS-SLAM successfully completes all 15 sequences. These results demonstrate that classical sparse visual-inertial estimation provides accurate and robust camera tracking for Gaussian mapping without relying on dense visual estimation.

\subsection{Rendering Quality}

Table~\ref{tab:rendering} presents the online rendering quality on the three datasets. Among methods completing all sequences of each dataset, HyViGS-SLAM achieves the best mean PSNR, SSIM, and LPIPS across all three datasets. Our method ranks first or second in 42 out of 45 per-sequence metric comparisons, achieving the lowest LPIPS on 14 out of 15 sequences. Compared with VIGS-SLAM on the 11 sequences with valid trajectories for both methods, our method achieves slightly lower PSNR (22.23 vs. 22.28~dB), higher SSIM (0.786 vs. 0.759), and lower LPIPS (0.353 vs. 0.449).

Fig.~\ref{fig:rendering_comparison} presents qualitative rendering comparisons across the three datasets. While several baseline methods exhibit blurred textures, incomplete structures, and visible rendering artifacts, HyViGS-SLAM better preserves fine-grained textures and structural details, such as wall decorations in ORI, road surfaces and building facades in Oxford Spires, and construction structures in Hilti 2026. Both quantitative and qualitative results demonstrate that our method achieves high-quality rendering without additional offline refinement.

\subsection{Ablation Studies}

\noindent\textbf{Batch-wise Mapping and Density Control.} We evaluate batch-wise mapping (BM) and batch-based density control (BDC) on ORI and Oxford Spires. For each sequence, all four configurations use the same input keyframes, geometric predictions, initial Gaussian map, and number of optimization iterations. Table~\ref{tab:ablation} reports averages over five sequences per dataset.

With conventional iteration-based density control, BM improves PSNR, SSIM, and LPIPS on both datasets. Adding BDC to BM reduces the number of Gaussians by 19.4\% on ORI and 22.1\% on Oxford Spires. PSNR increases by 0.47~dB on ORI and decreases by 0.08~dB on Oxford Spires, where mapping time also falls by 11.7\%. Compared with the baseline without either strategy, combining BM and BDC improves PSNR by 0.63~dB on ORI and 0.14~dB on Oxford Spires while reducing the number of Gaussians by 9.3\% and 20.3\%, respectively.

%%%%%%%%%%%%%%%%%%%%%%%%%%%%%% TABLE III %%%%%%%%%%%%%%%%%%%%%%%%%%%%%%
\begin{table}[t]
    \centering
    \caption{Ablation study of the proposed mapping strategies on ORI and Oxford Spires.}
    \label{tab:ablation}
    \setlength{\tabcolsep}{3.5pt}
    \renewcommand{\arraystretch}{1.12}
    \resizebox{\columnwidth}{!}{
    \begin{tabular}{lcc|ccccc}
        \toprule
        Dataset & BM & BDC
        & PSNR$\uparrow$
        & SSIM$\uparrow$
        & LPIPS$\downarrow$
        & \#GS (K)$\downarrow$
        & Time (s)$\downarrow$ \\
        \midrule
        \multirow{4}{*}{ORI}
        & $\times$ & $\times$
        & 22.11 & 0.774 & 0.353 & 219.46 & 281.90 \\
        & \checkmark & $\times$
        & 22.27 & 0.777 & 0.348 & 246.96 & \underline{272.41} \\
        & $\times$ & \checkmark
        & \underline{22.66} & \underline{0.786} & \underline{0.338}
        & \textbf{171.47} & \textbf{265.08} \\
        & \checkmark & \checkmark
        & \textbf{22.74} & \textbf{0.788} & \textbf{0.336}
        & \underline{199.07} & 272.50 \\
        \midrule
        \multirow{4}{*}{\shortstack{Oxford\\Spires}}
        & $\times$ & $\times$
        & 22.35 & 0.759 & 0.348 & 575.28 & 867.03 \\
        & \checkmark & $\times$
        & \textbf{22.57} & \textbf{0.763} & \textbf{0.344}
        & 589.02 & 810.85 \\
        & $\times$ & \checkmark
        & 22.39 & 0.756 & 0.352 & \textbf{425.29} & \textbf{667.70} \\
        & \checkmark & \checkmark
        & \underline{22.49} & \underline{0.760} & \underline{0.347}
        & \underline{458.72} & \underline{715.60} \\
        \bottomrule
    \end{tabular}}\par
    \vspace{2mm}
    \parbox{\columnwidth}{\footnotesize
        BM: Batch-wise Mapping.
        BDC: Batch-based Density Control.
        Time denotes the Gaussian mapping runtime.
        The results are averaged over five sequences
        for each dataset.
    }
    \vspace{-0.4cm}
\end{table}
%%%%%%%%%%%%%%%%%%%%%%%%%%%%%% TABLE III %%%%%%%%%%%%%%%%%%%%%%%%%%%%%%

\begin{figure}[!t]
  \centering
  \includegraphics[width=\columnwidth]{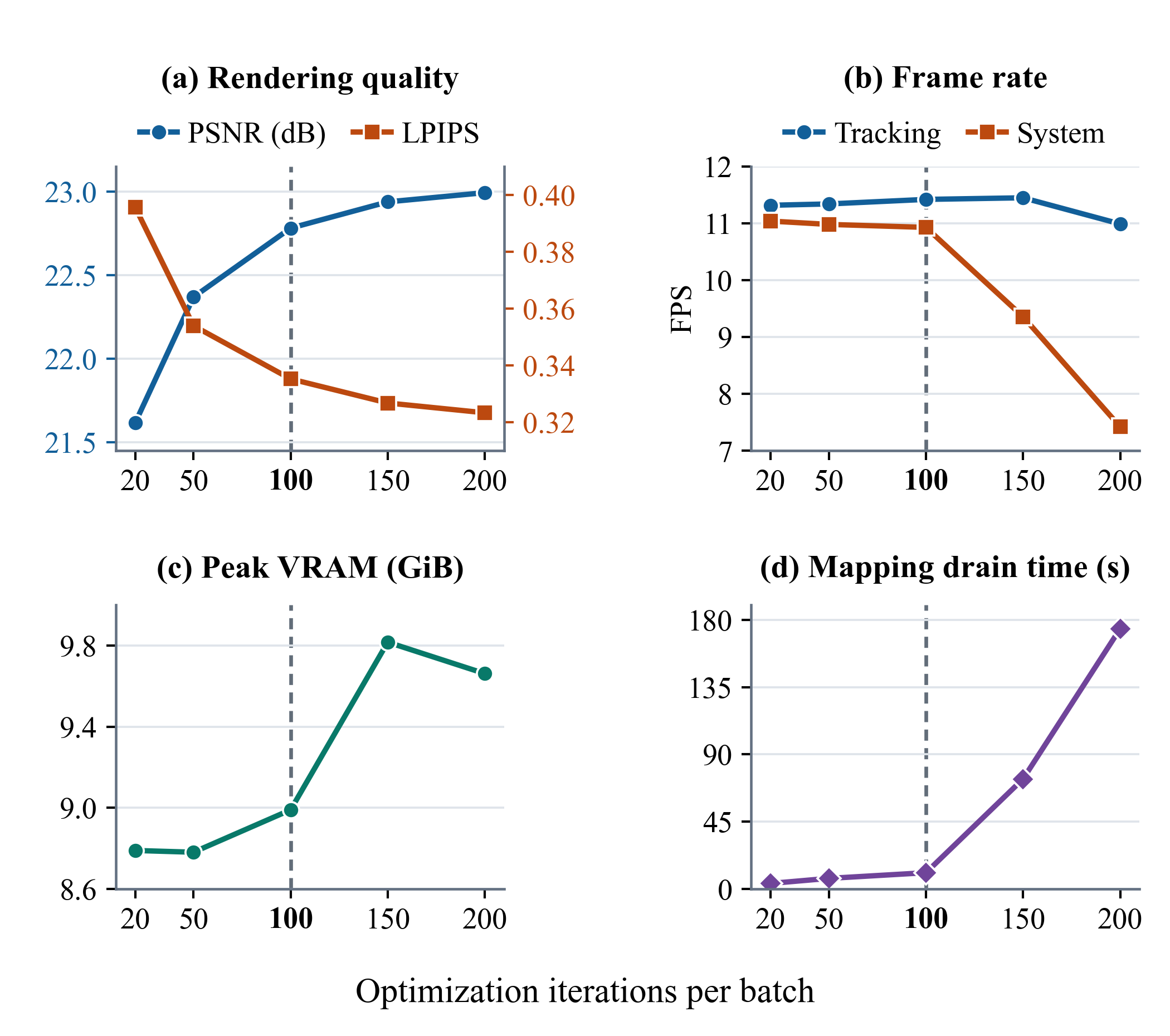}
  \vspace{-0.8cm}
  \caption{Effect of the per-batch optimization budget $T_{\mathrm{opt}}$ on (a) rendering quality, (b) tracking and end-to-end frame rates, (c) peak GPU memory usage, and (d) mapping drain time. Dashed lines mark 100 iterations per batch.}
  \label{fig:optimization_budget}
  \vspace{-0.6cm}
\end{figure}

\noindent\textbf{Effect of the Optimization Budget.} We vary the number of optimization iterations per batch, $T_{\mathrm{opt}}$, on ORI. As shown in Fig.~\ref{fig:optimization_budget}, increasing $T_{\mathrm{opt}}$ from 20 to 100 raises PSNR from 21.62 to 22.78~dB and lowers LPIPS from 0.396 to 0.335, while the system runs at over 10.9~FPS. Doubling the budget to 200 improves PSNR by only 0.21~dB but slows the system to 7.42~FPS and increases mapping drain time from 10.83 to 174.14~s. We therefore use 100 iterations per batch to balance rendering quality and online processing efficiency.

% \begin{figure}[!t]
%   \centering
%   \includegraphics[width=1.0\linewidth]{figures/kitti_mapping.png}
%   \vspace{-0.6cm}
%   \caption{Large-scale outdoor reconstruction over a 920 m trajectory with approximately 20.1 million 3D points before voxel downsampling.}
%   \label{fig:kitti_mapping}
%   \vspace{-0.6cm}
% \end{figure}

\subsection{Computational Efficiency}

We evaluate computational efficiency on ORI sequences R03--R05, where all three methods complete tracking and Gaussian mapping. All methods run on the same hardware without offline refinement.

\noindent\textbf{Runtime Breakdown.} Table~\ref{tab:runtime_breakdown} reports the average runtime of each module in HyViGS-SLAM on R03. Online tracking takes 88.57 ms per input frame, while GFM prediction and Gaussian mapping take 654.93 ms and 11.40 s per batch, respectively. Gaussian mapping takes the most time. Because the three modules run asynchronously, tracking runs at 11.29~FPS and the full system runs at 10.65~FPS.

%%%%%%%%%%%%%%%%%%%%%%%%%%%%%% TABLE IV %%%%%%%%%%%%%%%%%%%%%%%%%%%%%%
\begin{table}[t]
  \centering
  \caption{Runtime breakdown of HyViGS-SLAM.}
  \label{tab:runtime_breakdown}
  \setlength{\tabcolsep}{4pt}
  \renewcommand{\arraystretch}{1.15}
  \fontsize{7.91bp}{9pt}\selectfont
  \begin{tabular*}{\columnwidth}{@{\extracolsep{\fill}}llc}
      \toprule
      \textbf{Group} & \textbf{Module} & \textbf{Time} \\
      \midrule
      Tracking & Online Tracking & 88.57 ms/frame \\
      \midrule
      \multirow{2}{*}{Mapping}
      & GFM Prediction & 654.93 ms/batch \\
      & Gaussian Mapping & 11.40 s/batch \\
      \midrule
      \multirow{2}{*}{Loop Closure}
      & Loop Detection & 99.08 ms/KF \\
      & Pose Graph Optimization & 35.03 ms/event \\
      \bottomrule
  \end{tabular*}\par
  \vspace{2pt}

  \begin{minipage}{\columnwidth}
      \footnotesize\raggedright
      \textit{Note.} All timings are measured during online operation with a batch size of 10 keyframes. Gaussian mapping time includes map initialization and waiting for loop closure events.
  \end{minipage}
  \vspace{-0.25cm}
\end{table}
%%%%%%%%%%%%%%%%%%%%%%%%%%%%%% TABLE IV %%%%%%%%%%%%%%%%%%%%%%%%%%%%%%

\noindent\textbf{Efficiency Comparison.} We compare HyViGS-SLAM with two visual-inertial GS-SLAM systems, VINGS-Mono and VIGS-SLAM. As shown in Table~\ref{tab:efficiency_comparison}, HyViGS-SLAM averages 10.76~FPS for tracking and 10.32~FPS end to end across R03--R05, with a mean peak GPU memory usage of 8.91~GiB. The 10.32~FPS shown in Fig.~\ref{fig:motivation}(b) is $2.36\times$ the reported frame rate of VINGS-Mono and $3.02\times$ that of VIGS-SLAM. Our reported peak GPU memory usage is 57.9\% and 71.8\% lower, respectively. Moreover, our method maintains a compact Gaussian map with only 204.52K primitives, reducing the number of Gaussians by 95.2\% and 78.0\% compared with the two baselines, respectively. The resulting maps average 13.91~MB, compared with 1047.64~MB for VINGS-Mono and 63.10~MB for VIGS-SLAM. Combined with the rendering results, these comparisons demonstrate that HyViGS-SLAM achieves high-quality rendering at a lower computational and memory cost.

%%%%%%%%%%%%%%%%%%%%%%%%%%%%%% TABLE V %%%%%%%%%%%%%%%%%%%%%%%%%%%%%%
\begin{table}[t]
    \centering
    \caption{Computational efficiency averaged over ORI R03--R05}
    \label{tab:efficiency_comparison}
    \setlength{\tabcolsep}{3pt}
    \renewcommand{\arraystretch}{1.1}
    \fontsize{7.91bp}{9pt}\selectfont
    \begin{tabular*}{\columnwidth}{@{\extracolsep{\fill}}lccc}
        \toprule
        \textbf{Metric} & VINGS-Mono & VIGS-SLAM & Ours \\
        \midrule
        Tracking FPS $\uparrow$
        & 4.47 & 3.42 & \textbf{10.76} \\
        System FPS $\uparrow$
        & 4.37 & 3.42 & \textbf{10.32} \\
        Peak VRAM (GiB) $\downarrow$
        & 21.15 & 31.64 & \textbf{8.91} \\
        \# Gaussians (K) $\downarrow$
        & 4293.60 & 927.94 & \textbf{204.52} \\
        Map Size (MB) $\downarrow$
        & 1047.64 & 63.10 & \textbf{13.91} \\
        \bottomrule
    \end{tabular*}\par
    \vspace{2pt}

    \begin{minipage}{\columnwidth}
        \footnotesize\raggedright
        \textit{Note.} Tracking FPS is the number of frames tracked per second with online mapping enabled. System FPS accounts for the total runtime until final map export is completed.
    \end{minipage}
    \vspace{-0.6cm}
\end{table}

%%%%%%%%%%%%%%%%%%%%%%%%%%%%%% TABLE V %%%%%%%%%%%%%%%%%%%%%%%%%%%%%%

%%%%%%%%%%%%%%%%%%%%%%%%%%%%%%%%%%%%%%CONCLUSION%%%%%%%%%%%%%%%%%%%%%%%%%%%%%%
\vspace{-0.2cm}
\section{Conclusion}
In this letter, we presented HyViGS-SLAM, an efficient hybrid GS-SLAM system that combines classical visual-inertial estimation with geometric foundation models. Classical visual-inertial estimation provides accurate and efficient localization, while a GFM predicts dense geometric priors conditioned on the estimated camera poses for Gaussian mapping. The three modules run asynchronously to meet their different real-time requirements. We further proposed a batch-wise Gaussian mapping strategy that organizes map expansion and optimization at the batch level and decouples density control from the optimization budget to reduce map redundancy and improve mapping efficiency. Experiments on multiple real-world datasets demonstrate that HyViGS-SLAM achieves competitive localization accuracy and high-quality rendering while improving online processing efficiency and reducing GPU memory consumption and map size compared with the evaluated visual-inertial GS-SLAM systems. Future work will focus on closer integration of visual-inertial estimation and learned geometric priors, as well as adaptive Gaussian mapping for long-term operation in large-scale environments.

% \addtolength{\textheight}{-12cm}

%%%%%%%%%%%%%%%%%%%%%%%%%%%%%%%%%%%%%%%%%%%%%%%%%%%%%%%%%%%%%%%%%%%%%%%%%%%%%%%%

\bibliographystyle{IEEEtran}
\bibliography{ref}
\end{document}